\pdfoutput=1
\documentclass[10pt,twocolumn,letterpaper]{article}
\usepackage[pagenumbers]{cvpr}
\usepackage{colortbl}
\usepackage{microtype}
\usepackage{stfloats}

\definecolor{DCInk}{HTML}{141413}
\definecolor{DCIvory}{HTML}{FAF9F5}
\definecolor{DCClay}{HTML}{D97757}

\newcommand{\DCours}[1]{\textcolor{DCClay}{\rule[-0.1ex]{1.5pt}{1.1ex}}\hspace{0.45em}\textbf{#1}}

\usepackage{tabularx}

\usepackage{pifont}
\usepackage{fontawesome5}

\definecolor{cvprblue}{rgb}{0.21,0.49,0.74}
\usepackage[pagebackref,breaklinks,colorlinks,allcolors=cvprblue]{hyperref}
\def\confName{CVPR}
\def\confYear{2027}

\hypersetup{%
  pdftitle={DriveVerse: Agentic Driving World Modeling for Generation, Simulation and Evaluation},
  pdfauthor={Tianyi Yang, Chenjin Wang, Zexuan Wen, Tiangang Luo, Tianle Chen, Zihan Zhou, Jun Gao, Wenzheng Chen}
}
\title{DriveVerse: Agentic Driving World Modeling\\for Generation, Simulation and Evaluation}
\author{%
  Tianyi Yang\textsuperscript{1,2*},
  Chenjin Wang\textsuperscript{1*},
  Zexuan Wen\textsuperscript{3*},
  Tiangang Luo\textsuperscript{2*},\\
  Tianle Chen\textsuperscript{1$\dagger$},
  Zihan Zhou\textsuperscript{2},
  Jun Gao\textsuperscript{4,5},
  Wenzheng Chen\textsuperscript{1$\ddagger$}\\[0.25em]
  {\normalsize \textsuperscript{1}Peking University \qquad \textsuperscript{2}Beijing University of Posts and Telecommunications}\\
  {\normalsize \textsuperscript{3}Sichuan University \qquad \textsuperscript{4}University of Michigan \qquad \textsuperscript{5}NVIDIA}\\[0.45em]
  {\normalsize\sffamily
    \href{https://young-tianyi.github.io/driveverse/}{\faGlobe\hspace{0.35em}Project Page}
    \qquad
    \href{https://github.com/young-tianyi/driveverse}{\faGithub\hspace{0.35em}Code}
    \qquad
    \href{https://huggingface.co/datasets/Young857/DriveVerse-Final90}{\faDatabase\hspace{0.35em}Benchmark}
  }
}
\begin{document}
\twocolumn[{%
  \renewcommand\twocolumn[1][]{#1}%
  \maketitle
  \vspace{-1.8em}
  \begin{center}
    \captionsetup{type=figure,hypcap=false}
    \includegraphics[width=\linewidth]{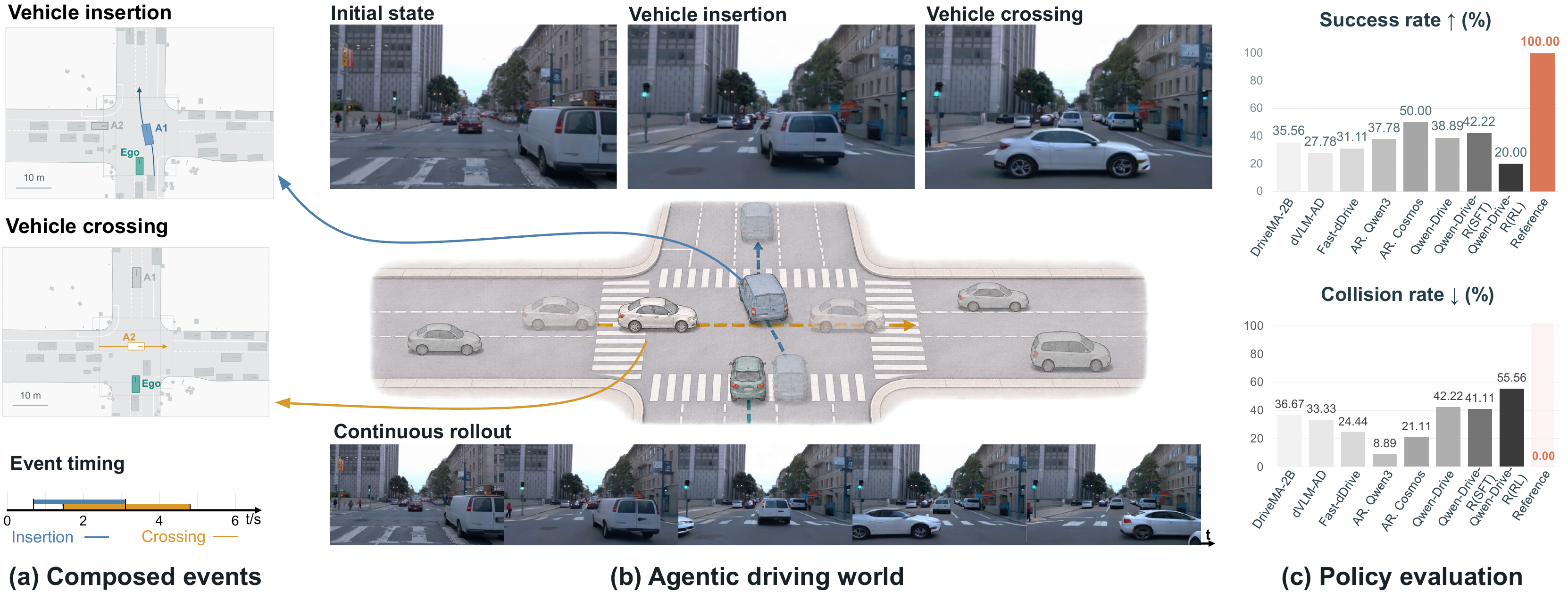}
    \captionof{figure}{\textbf{Controllable safety-critical scenario generation with DriveVerse.} \textbf{(a)} The example scenario combines vehicle insertion and crossing events with controlled timing to construct a driving challenge. \textbf{(b)} Agent-driven interactions evolve the same scenario, while a video model generates its visual observations. \textbf{(c)} Success and collision rates measured on our benchmark characterize policy performance, while successful reference policy rollouts provide empirical evidence that the corresponding scenarios are solvable. AR denotes AnchorReasoning.}
    \label{fig:teaser}
  \end{center}
  \vspace{0.5em}
}]
\begingroup
  \renewcommand{\thefootnote}{}
  \begin{NoHyper}
  \footnotetext{\textsuperscript{*}Equal contribution. \quad \textsuperscript{$\dagger$}Project leader. \quad \textsuperscript{$\ddagger$}Corresponding author.}
  \end{NoHyper}
\endgroup
\begin{abstract}
Controllable video generation synthesizes high-fidelity driving views, offering a promising foundation for interactive driving simulation. However, traffic events and participant behavior remain encoded in externally supplied layouts and trajectories rather than generated autonomously as the world evolves. We introduce DriveVerse, an agentic driving world model that autonomously constructs safety-critical scenarios and supports closed-loop interaction with driving policies. Built around a shared harness, DriveVerse integrates VLM-based subagents, a traffic execution layer, and a controllable multi-view video generator. Its inner interaction loop couples event composition, online actor control, state updates, and multi-view synthesis, while its outer refinement loop uses reference-grounded solvability assessment and experience memory to guide scenario construction. Using this framework, we construct the DriveVerse Benchmark of 90 Waymo-grounded scenarios featuring compound traffic conflicts, each supported by a successful reference rollout. Across 720 closed-loop rollouts, eight driving-policy configurations achieve success rates of only 20--50\%, exposing substantial capability gaps. Further experiments validate targeted online actor control, reference-policy competence, and experience-guided scenario refinement.
\end{abstract}

\section{Introduction}
\label{sec:introduction}

Advancing autonomous driving requires interactive environments for policy development and evaluation~\cite{caesar2022nuplan,jia2024bench2drive,ljungbergh2024neuroncap,tian2026simscale}.
Conventional approaches typically rely on simulators such as CARLA~\cite{dosovitskiy2017carla,li2023metadrive,gulino2023waymax} to provide controlled and repeatable environments.
However, constructing diverse, safety-critical scenarios in simulators still demands substantial manual effort to specify events and participant behavior~\cite{fremont2019scenic}.
Their reliance on handcrafted visual assets and graphics-based rendering also creates a substantial visual sim-to-real gap~\cite{tobin2017domain,hoffman2018cycada}.
These limitations motivate driving environments that combine scalable scenario construction with realistic visual observations grounded in real-world data~\cite{wei2024chatsim,you2024bench2driver,yang2025drivearena,chi2026agentgarten}.

Advances in controllable video generation provide a promising foundation for building visually realistic driving environments~\cite{hu2023gaia1,wang2024drivewm,gao2024vista,xpeng2026xworld16}.
These models learn visual appearance from real-world driving data and can produce high-fidelity videos conditioned on road layouts, traffic participants, and camera viewpoints without requiring handcrafted visual assets~\cite{wang2024drivedreamer,gao2024magicdrive,gao2025magicdrivev2,li2025cosmosdrivedreams,chen2026driveforge}.
However, in this formulation, traffic events, participant behavior, and interaction patterns are encoded in externally supplied layouts and trajectories, rather than generated autonomously as the world evolves from an initial state~\cite{zhao2024drivedreamer2,gao2025magicdrivev2}.
These models therefore provide a visual generation component but do not, on their own, constitute an interactive traffic world.
Therefore, building environments that capture the complexity and variability of real-world traffic requires additional mechanisms that generate diverse events, adapt participant behavior to ego actions, and update the world state as these interactions unfold~\cite{suo2021trafficsim,basant2026omnidreams,yan2026causaldrive}.

To bridge this gap, we introduce \textbf{DriveVerse}, an \emph{agentic driving world model} that autonomously constructs diverse safety-critical scenarios and supports closed-loop interaction with driving policies.
The framework is built around a shared harness that integrates VLM-based subagents, a traffic execution layer, and a controllable multi-view video generator.
Within this harness, the subagents coordinate scenario construction, guide online participant interactions, and assess closed-loop outcomes.
The execution layer updates the traffic state, which the video generator uses to produce synchronized camera observations and provide visual feedback to the driving policy.

Specifically, our framework operates through two coupled loops: an \emph{inner interaction loop} for closed-loop interaction with the driving policy and an \emph{outer refinement loop} for iterative scenario refinement.
The inner loop brings together scenario generation, online actor control, state execution, and visual synthesis to construct and run interactive traffic scenarios.
The Scenario Generation Subagent first composes participant missions, event combinations, and temporal relationships into an executable scenario.
The execution layer updates the structured world state from ego decisions and actor responses, and the video generator uses this state to synthesize multi-view observations that feed back to the driving policy.
As the rollout unfolds, the Adversarial Simulation Subagent controls surrounding actors online in response to the evolving traffic state to create challenging and realistic safety-critical interactions.
The outer loop couples the Solvability Assessment Subagent with an experience memory to evaluate scenario solvability and guide subsequent refinement.
The assessment subagent evaluates an agentic reference policy and the tested policy through separate closed-loop rollouts under matched initial conditions and traffic-control rules.
To verify scenario solvability and identify policy capability gaps, we use successful reference rollouts as empirical evidence of feasible solutions and examine tested-policy failures on those same scenarios.
The resulting execution feedback, policy outcomes, and assessment lessons are recorded in the experience memory and retrieved to guide subsequent scenario construction and interaction design.

Building on this framework, we construct the \textbf{DriveVerse Benchmark}, a curated suite of 90 safety-critical scenarios grounded in real-world Waymo scenes~\cite{sun2020waymo}.
These scenarios combine interacting risk factors with successive or overlapping traffic events to assess how driving policies handle compound traffic conflicts.
Each scenario is supported by a successful agentic reference rollout, providing empirical evidence that a feasible driving solution exists.
We evaluate eight driving-policy configurations across 720 closed-loop rollouts and observe success rates of only 20--50\%, demonstrating DriveVerse's ability to construct challenging yet empirically solvable scenarios that expose capability gaps in the evaluated policies.

Further experiments demonstrate targeted online actor control
that creates safety-critical interactions while respecting road
boundaries and avoiding non-target contacts. They also validate
the reference policy's competence in providing feasible driving
solutions and support the use of experience feedback for scenario
refinement. Together, these results support DriveVerse's ability
to iteratively construct and refine challenging yet empirically
solvable traffic scenarios.

To summarize, our main contributions are:
\begin{itemize}
    \item \textbf{Agentic driving world modeling.}
    We present DriveVerse, an agentic world model that couples executable traffic state and controllable multi-view generation with VLM agents to actively construct and run interactive driving worlds.

    \item \textbf{Closed-loop interaction and experience-guided refinement.}
    We pair responsive online actor control with reference-grounded solvability assessment and an experience memory to construct challenging scenarios with demonstrated driving solutions.

    \item \textbf{A benchmark of compound, empirically solvable scenarios.}
    We establish a 90-scenario closed-loop benchmark and evaluate eight driving-policy configurations across 720 rollouts, exposing substantial capability gaps in interactive driving.
\end{itemize}

\section{Related Work}
\label{sec:related_work}

\noindent\textbf{Controllable Driving Visual Generation.}
Controllable driving visual generation has progressed from
structured scene conditioning to action-responsive observation
synthesis. DriveDreamer~\cite{wang2024drivedreamer} learns video
generation under traffic constraints, and
DriveDreamer-2~\cite{zhao2024drivedreamer2} uses an LLM to translate
user requests into actor trajectories. MagicDrive and
MagicDrive-V2~\cite{gao2024magicdrive,gao2025magicdrivev2} advance
geometric control and multi-view consistency. Recent models further improve
controllability and responsiveness. X-World~1.6~\cite{xpeng2026xworld16}
strengthens semantic control and cross-camera consistency.
CausalDrive~\cite{yan2026causaldrive} predicts text-controlled
traffic reactions conditioned on ego motion, without requiring
future NPC layouts. OmniDreams~\cite{basant2026omnidreams} supports
real-time autoregressive action-conditioned video generation for
closed-loop simulation, and DriveForge~\cite{chen2026driveforge} introduces an open foundation for multi-camera driving video synthesis and real-time simulation. These advances provide visual foundations following scene conditions and respond to driving actions.
DriveVerse builds on controllable visual synthesis by placing event
composition, online actor control, and experience-guided scenario
construction under explicit agent decision-making.

\begin{figure}[t]
    \centering
    \includegraphics[width=\columnwidth]{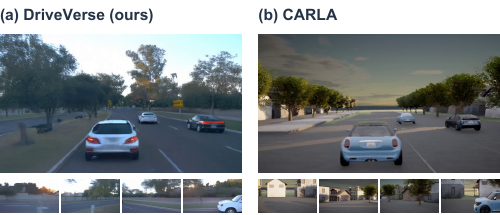}
    \caption{\textbf{Multi-view observation comparison.}
DriveVerse (a) and CARLA (b) visualize the same traffic scenario, highlighting differences in vehicle appearance, road textures, and surrounding vegetation across camera views.}
    \label{fig:r49_rendering_comparison}
\end{figure}

\noindent\textbf{Interactive and Agent-Driven Driving Simulation.}
CARLA~\cite{dosovitskiy2017carla}
(Figure~\ref{fig:r49_rendering_comparison}(b)) and
MetaDrive~\cite{li2023metadrive} provide executable traffic
environments with graphics-based rendering.
DriveArena~\cite{yang2025drivearena} and
Bench2Drive-R~\cite{you2024bench2driver} combine traffic rollout
with learned visual synthesis for closed-loop driving evaluation.
ChatSim~\cite{wei2024chatsim} uses collaborative LLM agents for
language-guided scene editing, while
AgentGarten~\cite{chi2026agentgarten} couples executable world
backends with neural rendering beyond driving.
DriveVerse (Figure~\ref{fig:r49_rendering_comparison}(a))
combines controllable multi-view visual synthesis with agent-driven
scenario construction and responsive online actor control,
using evaluation feedback to guide subsequent scenario generation.

\noindent\textbf{Safety-Critical Scenario Generation and Evaluation.}
Closed-loop benchmarks such as nuPlan~\cite{caesar2022nuplan} and
Bench2Drive~\cite{jia2024bench2drive} assess driving policies through
sequential rollouts. Adversarial generation actively constructs
challenging evaluation conditions. AdvSim~\cite{wang2021advsim}
perturbs actor trajectories and updates simulated LiDAR observations
to expose autonomy failures. STRIVE~\cite{rempe2022strive} optimizes
the latent space of a learned traffic model to induce collisions,
then searches for a successful driving solution.
CompoSIA~\cite{zhan2026composia} synthesizes adversarial driving
videos through disentangled control of scene structure, object
identity, and ego actions. More broadly,
PAIRED~\cite{dennis2020paired} uses performance differences between
protagonist and antagonist policies to guide regret-based environment
design for reinforcement learning. VILTA~\cite{chen2026vilta}
integrates a VLM into closed-loop policy training, directly editing the future trajectories to construct challenging interactions.
DriveVerse couples compound-event construction and online actor control with controllable multi-view visual synthesis, using successful reference rollouts to provide
empirical solvability evidence. Assessment feedback guides subsequent scenario generation to target driving-policy capability gaps.

\section{DriveVerse Framework}
\label{sec:framework}

\begin{figure*}[t]
  \centering
  \includegraphics[width=\textwidth]{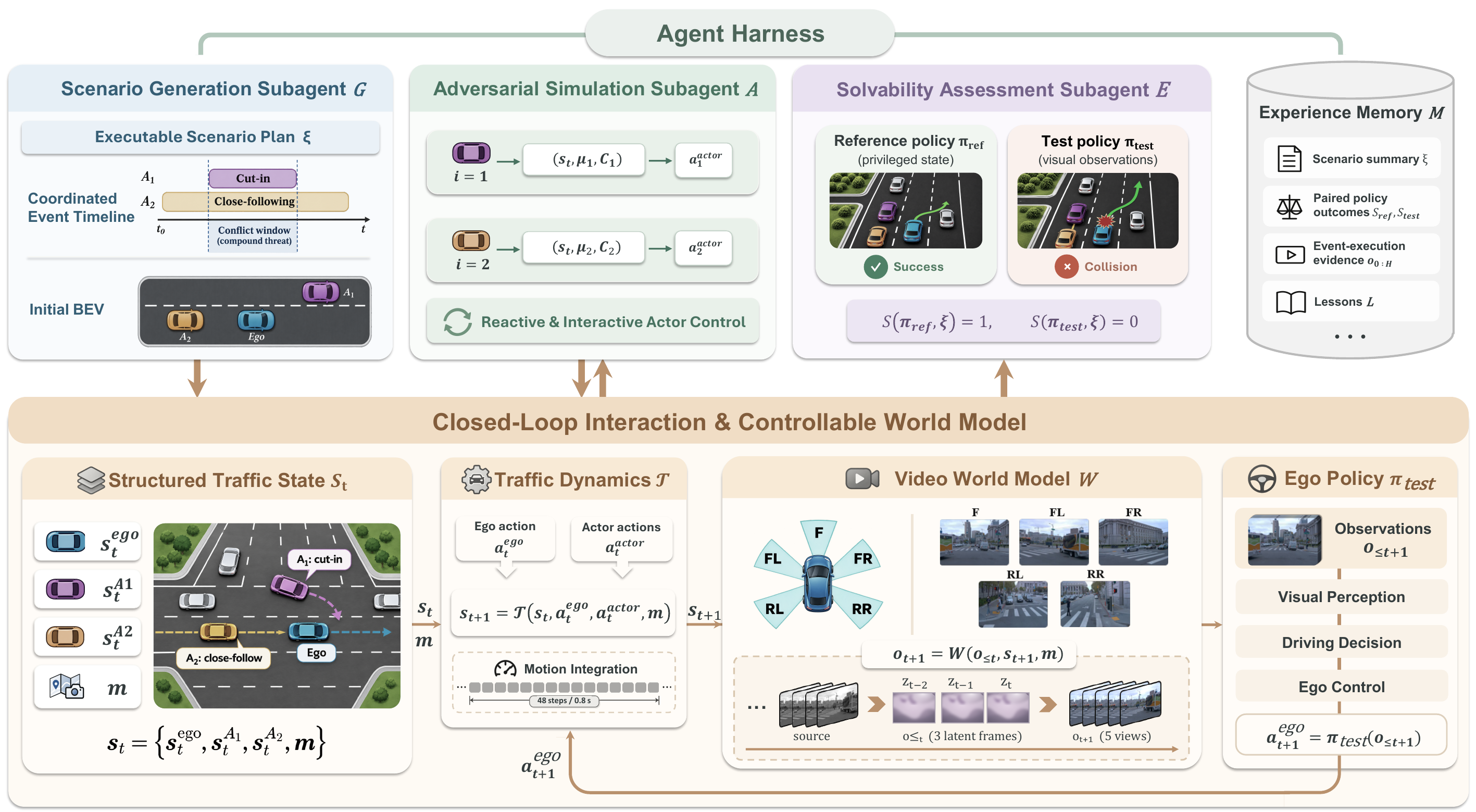}
  \caption{\textbf{Overview of the DriveVerse framework.}
  A shared harness coordinates three VLM-based subagents for scenario generation, adversarial actor control, and solvability assessment.
  The \emph{inner interaction loop} couples ego and actor actions, traffic dynamics, and an existing multi-view video generator that provides synchronized observations for ego decisions.
  And the \emph{outer refinement loop} stores scenario and evaluation evidence in experience memory to guide subsequent scenario generation.}
  \label{fig:pipeline}
\end{figure*}

DriveVerse is an agentic driving world model that couples executable
traffic state with controllable multi-view video generation.
As shown in Figure~\ref{fig:pipeline}, a shared harness coordinates
three VLM-based subagents for scenario generation, online actor
control, and solvability assessment. The \emph{inner interaction loop}
connects ego decisions, responsive actor controls, and multi-view
observation synthesis. The \emph{outer refinement loop} uses paired
reference and tested-policy outcomes, together with an experience
memory, to guide subsequent scenario construction.

\subsection{Closed-Loop Interaction}
\label{sec:closed_loop_interaction}

The inner interaction loop connects the tested driving policy with
an evolving traffic world. Let $s_t$ denote the structured traffic
state, including participant poses and motion states, $o_t$ the
synchronized multi-view camera observations, and $m$ the road layout
and camera calibration. At each interaction step, the driving policy
selects an ego action $a_t^{\mathrm{ego}}$ from the visual observations.
The Adversarial Simulation Subagent uses the current traffic state
and assigned missions to generate controls for designated actors.
These combine with the remaining traffic controls to form
$a_t^{\mathrm{actor}}$.

Given these joint actions, the execution layer advances the traffic
state through a transition operator $\mathcal{T}$. A controllable
multi-view video generator $\mathcal{W}$ then synthesizes camera
observations conditioned on the updated state and visual history:
\begin{equation}
\begin{aligned}
    s_{t+1} &= \mathcal{T}
    \left(s_t, a_t^{\mathrm{ego}}, a_t^{\mathrm{actor}}, m\right), \\
    o_{t+1} &= \mathcal{W}
    \left(o_{\leq t}, s_{t+1}, m\right).
\end{aligned}
\label{eq:closed_loop_interaction}
\end{equation}
The generated observations inform the next ego decision, while
surrounding actors respond to the updated traffic state. Traffic
conflicts thus unfold through closed-loop exchanges in which ego
maneuvers and participant responses jointly shape subsequent states
and visual observations.

\subsection{Agentic Driving World Model}
\label{sec:agentic_world_model}

DriveVerse coordinates three VLM-based subagents through a shared
harness that connects their reasoning to traffic execution. Equipped
with role-specific contexts and skills, each subagent uses its
assigned objective, scene information, and execution feedback to
produce structured decisions for scenario compilation, online actor
control, or policy assessment. Execution results update these
contexts to inform subsequent reasoning~\cite{yao2023react}.

\noindent\textbf{Scenario Generation Subagent.}
Given a high-level driving objective and scene context, the Scenario
Generation Subagent composes executable traffic scenarios. It jointly
designs event combinations, participant missions, initial conditions,
and temporal relationships, organizing multiple events into
successive or overlapping conflicts. For each scenario, it specifies
behavioral interaction profiles describing the intended maneuver
timing, intensity, and actor coordination. Varying these profiles
supports different realizations of individual event categories and
combinations of conflicts within the same road layout. The resulting
plan is compiled into executable configurations that initialize the
traffic state and assign missions and interaction profiles to
designated participants.

\noindent\textbf{Adversarial Simulation Subagent.}
Within the inner interaction loop, the Adversarial Simulation
Subagent translates assigned missions and behavioral interaction
profiles into responsive participant controls. Its context includes
actor-specific privileged state $s_t$, physical control limits $\mu_t$, and
previous control commands $C_t$, optionally augmented with the current images. The subagent generates short-horizon control proposals,
adapting maneuver timing and intensity to the ego vehicle's evolving
behavior under the prescribed motion constraints. These decisions
connect scenario-level intent to the actor controls
$a_t^{\mathrm{actor}}$ in Section~\ref{sec:closed_loop_interaction}.

\noindent\textbf{Solvability Assessment Subagent.}
The Solvability Assessment Subagent coordinates evaluation of the
reference and tested policies and diagnoses their closed-loop
rollouts. Evaluation routines measure safety, progress, and task
completion, while the subagent inspects trajectories, event summaries,
and visual evidence to assess which intended conflicts occurred and
how each policy responded. Successful reference rollouts provide
empirical solvability evidence. The subagent distills these findings
into structured diagnoses and transferable lessons for the outer
refinement loop. The paired evaluation protocol and experience
memory are detailed in Section~\ref{sec:solvability_curriculum}.

\subsection{Solvability-Aware Curriculum}
\label{sec:solvability_curriculum}

The outer refinement loop couples paired closed-loop evaluation with
experience-guided scenario construction~\cite{dennis2020paired,parkerholder2022accel}. For a generated scenario
$\xi$, the Solvability Assessment Subagent evaluates an agentic
reference policy $\pi_{\mathrm{ref}}$ and the tested policy
$\pi_{\mathrm{test}}$ through separate closed-loop rollouts under
matched initial scene configurations and traffic-control rules.
The reference reasons over privileged current-state information,
including ego motion, surrounding-actor geometry and kinematics,
and route context, to adapt its driving decisions online.

Let $S(\pi,\xi)\in\{0,1\}$ indicate whether policy $\pi$ achieves
collision-free completion with sufficient progress under the success
criteria in Section~\ref{sec:benchmark_metrics}. A scenario exposes
an empirical capability gap when
\begin{equation}
    S(\pi_{\mathrm{ref}},\xi)=1
    \quad\text{and}\quad
    S(\pi_{\mathrm{test}},\xi)=0.
\label{eq:capability_gap}
\end{equation}
The successful reference rollout demonstrates a concrete driving
solution under the scenario's interaction rules, while the
tested-policy failure identifies a challenge for that policy.
Together, these outcomes ground the identified capability gap in
empirical solvability evidence.

An experience memory~\cite{shinn2023reflexion} retains feedback from the broader set of
evaluated scenarios, including capability-gap samples, cases resolved
by both policies, and attempts with ineffective event execution.
Each record combines a scenario summary, paired policy outcomes,
event-execution evidence, and diagnostic lessons from the Solvability
Assessment Subagent. Before each generation round, the runtime
retrieves records relevant to the current scene and its interaction
opportunities~\cite{park2023generativeagents}. Effective encounters provide reusable conflict
mechanisms, while other outcomes guide adjustments to event
composition, actor selection, and interaction timing. The Scenario
Generation Subagent incorporates these experiences into subsequent
scenario plans. Their execution and assessment produce new memory
records, closing the outer refinement loop.

\subsection{Implementation Details}
\label{sec:implementation}

We implement all three subagents using GPT-6 Astra, with role-specific
skills supplied through task instructions. Within the shared harness,
structured input and output schemas connect their decisions to
interfaces for scenario compilation, online actor control,
and policy evaluation.

Closed-loop execution follows a multi-rate simulation schedule:
vehicle and actor motion is integrated at 60\,Hz, visual observations
are generated at 20\,Hz, and the ego policy replans at 1.25\,Hz,
aligned with the generation chunks. Each 0.8\,s decision interval
spans 48 integration steps and 16 camera frames. The ego control
command is held throughout the interval, and the resulting
traffic-state sequence conditions visual generation. Simulation
time pauses during model inference to synchronize state evolution,
visual observations, and policy decisions.

We use OpenDWM~\cite{opendwm2025} as the controllable multi-view video generator,
producing synchronized observations from five cameras at
$448\times256$ resolution per view. Generation is conditioned on
actor bounding boxes, local map geometry, camera calibration, and
ego motion. The first generation window uses source images as visual
context. Subsequent windows retain three previously generated latent
frames as context and generate the next chunk, aligned with the ego
decision intervals. The latest synchronized frames are supplied to
the driving policy. Scenario configurations, executed actions,
observation timestamps, and evaluation outcomes are logged for replay
and analysis.

\section{DriveVerse Benchmark}
\label{sec:benchmark}

\begin{figure}[t]
  \centering
  \includegraphics[width=\columnwidth]{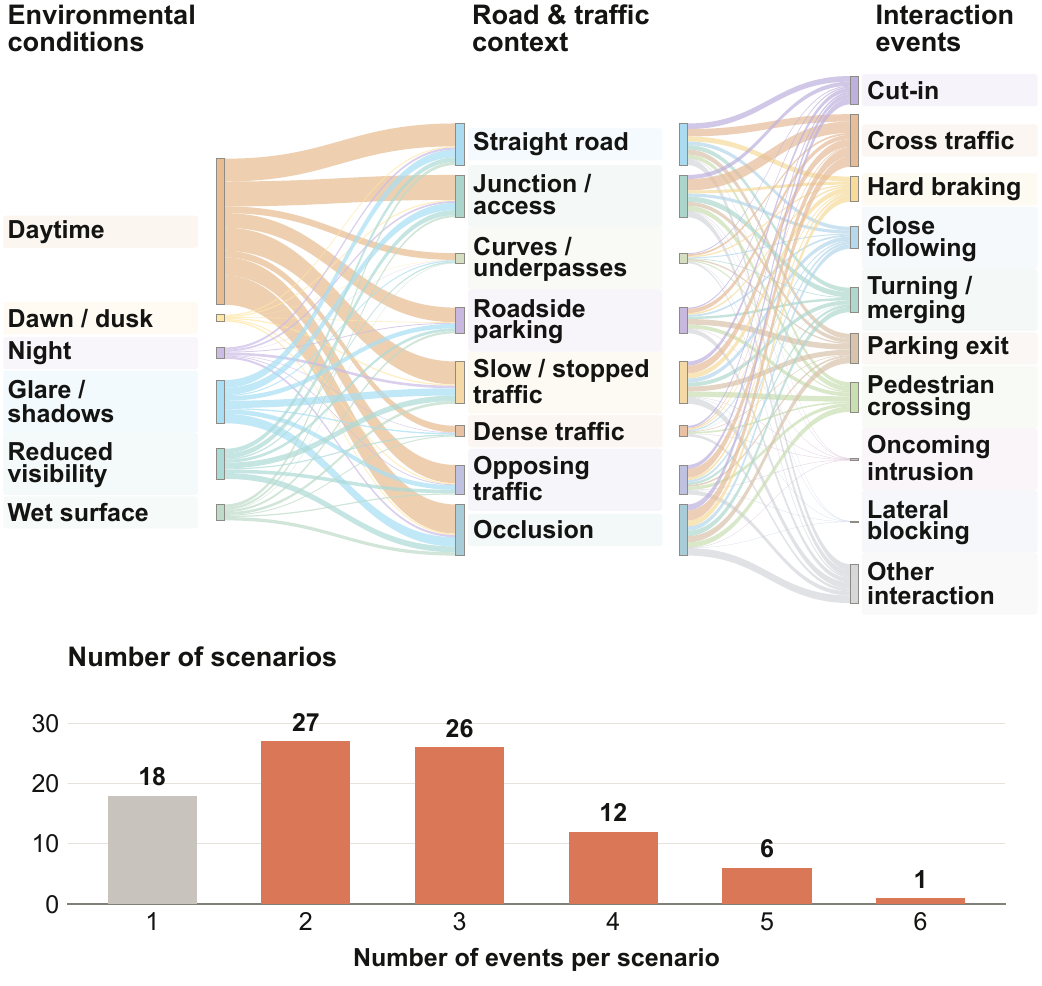}
  \caption{\textbf{DriveVerse benchmark composition across 90 scenarios.}
  \textbf{Top:} Environmental conditions, road and traffic context, and interaction
  events, with ribbons encoding normalized pairwise co-occurrence; each
  scenario contributes unit weight per column, divided equally among its
  labels. \textbf{Bottom:} Distribution of annotated events per scenario, where 80\% contain multiple events.}
  \label{fig:benchmark_statistics}
\end{figure}

\begin{figure*}[t]
    \centering
    \includegraphics[width=\textwidth]{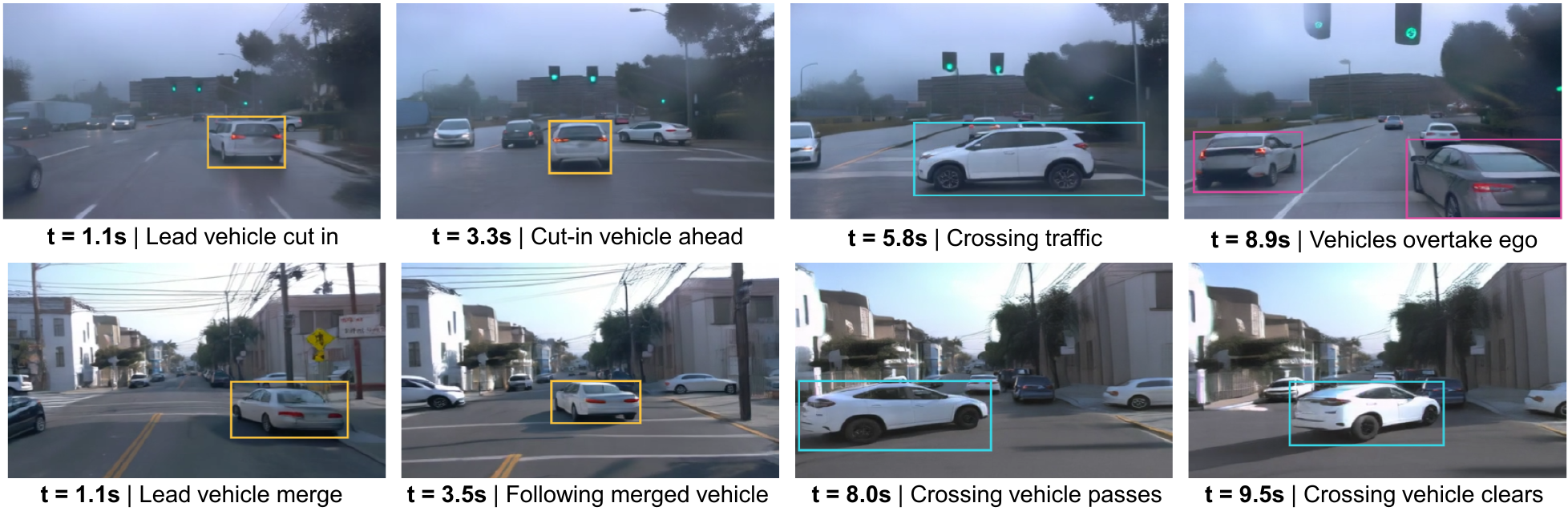}
    \caption{\textbf{Compound traffic interactions generated by DriveVerse.} \textbf{Top:} A lead-vehicle cut-in and junction merge are followed by crossing traffic and vehicles overtaking on both sides. \textbf{Bottom:} A lead-vehicle merge is followed by another vehicle crossing the ego path.
    Boxes mark cut-in/merging (yellow), crossing (cyan), and overtaking (magenta) vehicles. Timestamps denote simulation time.}
    \label{fig:compound_case}
\end{figure*}

We introduce the DriveVerse Benchmark, a curated suite of 90 safety-critical scenarios constructed from real-world Waymo scenes~\cite{sun2020waymo} using the DriveVerse pipeline.
Our benchmark focuses on assessing driving policies' ability to handle interacting risk factors and compound traffic conflicts in closed-loop visual simulation.
And we define metrics covering three key aspects of autonomous driving: task completion, safety, and driving quality to support a comprehensive evaluation of policy performance in
these scenarios.

\begin{table*}[t]
\centering
\color{DCInk}
\small
\setlength{\tabcolsep}{4pt}
\renewcommand{\arraystretch}{1.15}
\caption{\textbf{Evaluation metrics for the DriveVerse Benchmark.} Here $N$ is the number of scenarios; $S_i$ and $K_i$ indicate success and
collision, respectively. $\mathcal C$ denotes collision episodes, $t_i$ is the first-contact time, and $\mathbf v_i$ denotes 2D velocity. $m_i^{\rm comfort}/m_i$ is the fraction of comfortable segments; $\Delta s_i$ denotes route progress. $\langle\cdot\rangle$ averages available scenario scores. SR, CR, C, and E are percentages; OS ranges from 0 to 100. Arrows indicate the preferred direction.}
\label{tab:metric_definitions}
\begin{tabularx}{\textwidth}{@{\hspace{\tabcolsep}}>{\raggedright\arraybackslash}p{0.13\textwidth}>{\raggedright\arraybackslash}p{0.135\textwidth}>{\raggedright\arraybackslash}p{0.07\textwidth}>{\raggedright\arraybackslash}p{0.33\textwidth}>{\raggedright\arraybackslash}X@{\hspace{\tabcolsep}}}
\arrayrulecolor{DCClay}\toprule[0.8pt]
\arrayrulecolor{DCInk}
\rowcolor{DCIvory}
\rule{0pt}{2.5ex}\textbf{Dimension} & \textbf{Metric} & \textbf{Symbol} & \textbf{Definition or formula} & \textbf{Significance} \\
\midrule[0.35pt]
\textbf{Task completion} & Success rate & SR $\uparrow$
& $\frac{100}{N}\sum_{i=1}^{N} S_i$
& Collision-free completion with sufficient progress. \\
\addlinespace[3pt]
\textbf{Safety} & Collision rate & CR $\downarrow$
& $\frac{100}{N}\sum_{i=1}^{N} K_i$
& Frequency of ego collisions. \\
& Impact velocity & IV $\downarrow$
& $\frac{1}{|\mathcal C|}\sum_{i\in\mathcal C}\|\mathbf v_i^{\rm ego}(t_i)-\mathbf v_i^{\rm other}(t_i)\|_2$
& Collision severity at first contact (m/s). \\
\addlinespace[3pt]
\textbf{Driving quality} & Comfort & C $\uparrow$
& $100\langle C_i\rangle,\quad C_i=\frac{m_i^{\rm comfort}}{m_i}$
& Compliance with acceleration, angular-motion, and jerk bounds. \\
& Efficiency & E $\uparrow$
& $100\langle E_i\rangle,\quad E_i=\operatorname{clip}\!\left(\frac{\Delta s_i}{\Delta s_i^{\rm ref}},0,1\right)$
& Progress relative to the successful reference over the same interval. \\
\addlinespace[3pt]
\textbf{Overall} & Overall score & OS $\uparrow$
& $\frac{100}{N}\sum_{i=1}^{N} S_i\bigl(0.5C_i+0.5E_i\bigr)$
& Successful resolution with smooth and efficient driving. \\
\bottomrule[0.65pt]
\end{tabularx}
\end{table*}

\subsection{Benchmark Construction}
\label{sec:benchmark_construction}

\paragraph{Risk-factor and event composition.}
We organize scenario construction around a risk-factor taxonomy covering perceptual conditions, spatial constraints, and participant behavior.
Perceptual conditions such as occlusion and limited visibility can delay hazard detection, while spatial constraints imposed by road geometry and surrounding traffic restrict the ego vehicle's maneuvering options.
Participant behavior, such as braking, cutting in, or crossing the ego path, can create conflicts that policies must resolve under these perceptual and spatial constraints.
By combining these factors, we create encounters that test policy responses to multiple interacting sources of difficulty.
Figure~\ref{fig:benchmark_statistics} summarizes how these risk factors co-occur across the benchmark, alongside the distribution of interaction event counts per scenario.

We further structure these encounters by combining traffic events that occur successively or overlap in time.
Representative combinations include lead-vehicle braking accompanied by a close-range cut-in, a cut-in followed by crossing traffic, and a parking exit followed by a pedestrian crossing.
To resolve these encounters, policies must address immediate hazards while anticipating subsequent interactions and coordinating braking, gap selection, and yielding.
Figure~\ref{fig:compound_case} presents two reference-policy rollouts that illustrate how multiple traffic events unfold successively within individual scenarios.
Together, these risk-factor and event combinations test whether policies can resolve evolving traffic conflicts under multiple interacting constraints.

\paragraph{Scenario construction and curation.}

We translate these risk-factor and event combinations into concrete traffic encounters using the DriveVerse pipeline, which composes actor missions, event timing, and behavioral interaction profiles.
To ensure that the benchmark scenarios are both challenging and solvable, we first use SimWAM~\cite{zhao2026simwam} as the development policy to identify scenarios in which it collides.
We then verify scenario solvability through agentic reference rollouts and retain only successfully resolved cases.

The remaining scenarios undergo expert screening to further ensure realistic traffic interactions and visual quality.
Experts assess interaction intensity, event plausibility, consistency between visual observations and simulated states, participant identity stability, and rendering artifacts.
Through this process, we retain challenging, solvable, and visually realistic scenarios to form the final benchmark.

\subsection{Evaluation Protocol and Metrics}
\label{sec:benchmark_metrics}

We evaluate driving policies on the curated scenarios through closed-loop visual rollouts.
During each rollout, the ego policy acts on five-camera observations generated by OpenDWM~\cite{opendwm2025} from the current simulated state.
Ego actions and the responses of traffic participants following their assigned scenario missions jointly update this state.
OpenDWM then renders the updated state to provide the policy with subsequent observations, completing the feedback loop.

Drawing on Bench2Drive~\cite{jia2024bench2drive}, nuPlan~\cite{caesar2022nuplan}, and NeuroNCAP~\cite{ljungbergh2024neuroncap}, we assess these rollouts across three dimensions: task completion, safety, and driving quality.
Task completion is captured by success rate, which measures collision-free completion with sufficient progress.
Safety is assessed through collision rate and impact velocity, accounting for both collision frequency and severity.
For driving quality, comfort measures compliance with motion bounds, while efficiency compares route progress with the successful reference rollout over the same interval.

The overall score combines scenario success with an equally weighted average of comfort and efficiency.
By assigning zero contribution to unsuccessful scenarios, it rewards smooth and efficient driving only when the scenario is successfully resolved.
Table~\ref{tab:metric_definitions} summarizes all six metrics, with detailed computation procedures provided in the supplementary material.

\section{Experiments}
\label{sec:experiments}

\begin{table*}[t]
\centering
\color{DCInk}
\small
\setlength{\tabcolsep}{5pt}
\renewcommand{\arraystretch}{1.15}
\caption{\textbf{Closed-loop evaluation on the curated 90 DriveVerse scenarios.}
SR, CR, C, and E are percentages; IV is measured in m/s and averaged
over collision rollouts; OS ranges from zero to 100. Best results are in \textbf{bold}.}
\label{tab:driveverse_results}
\begin{tabularx}{\textwidth}{@{\hspace{\tabcolsep}}l*{6}{>{\centering\arraybackslash}X}@{\hspace{\tabcolsep}}}
\arrayrulecolor{DCClay}\toprule[0.8pt]
\arrayrulecolor{DCInk}
\rowcolor{DCIvory}
\rule{0pt}{2.5ex}\textbf{Policy}
& \textbf{SR} $\uparrow$
& \textbf{CR} $\downarrow$
& \textbf{IV} $\downarrow$
& \textbf{C} $\uparrow$
& \textbf{E} $\uparrow$
& \textbf{OS} $\uparrow$ \\
\midrule[0.35pt]
DriveMA-2B~\cite{zheng2026drivema} & 35.56 & 36.67 & 7.77 & 60.03 & \textbf{75.88} & 25.19 \\
dVLM-AD~\cite{ma2025dvlmad} & 27.78 & 33.33 & 9.82 & 45.42 & 58.29 & 14.42 \\
Fast-dDrive~\cite{zhang2026fastddrive} & 31.11 & 24.44 & 10.80 & 53.82 & 55.63 & 18.26 \\
\midrule[0.25pt]
AnchorReasoning (Qwen3)~\cite{bao2026anchorreasoning} & 37.78 & \textbf{8.89} & \textbf{3.07} & 42.15 & 43.90 & 17.10 \\
AnchorReasoning (Cosmos)~\cite{bao2026anchorreasoning} & \textbf{50.00} & 21.11 & 4.68 & 16.89 & 65.40 & 19.52 \\
\midrule[0.25pt]
Qwen-Drive~\cite{zhou2026qwendrive} & 38.89 & 42.22 & 7.55 & 83.94 & 75.20 & 30.95 \\
Qwen-Drive-R (SFT)~\cite{zhou2026qwendrive} & 42.22 & 41.11 & 7.81 & \textbf{84.45} & 75.18 & \textbf{33.26} \\
Qwen-Drive-R (RL)~\cite{zhou2026qwendrive} & 20.00 & 55.56 & 8.18 & 79.80 & 75.24 & 14.70 \\
\bottomrule[0.65pt]
\end{tabularx}
\end{table*}

\subsection{Benchmark Evaluation}
\label{sec:benchmark_evaluation}

To assess how effectively DriveVerse exposes driving-policy
capability gaps through compound traffic interactions, we evaluate
eight policy configurations on the curated 90-scenario benchmark,
yielding 720 closed-loop rollouts. We assess task completion,
safety, driving quality, and overall performance using the metrics
defined in Section~\ref{sec:benchmark_metrics}.

Table~\ref{tab:driveverse_results} demonstrates DriveVerse's ability
to construct challenging yet empirically solvable traffic
interactions. Although every scenario has a successful reference
rollout, the tested configurations achieve SRs of only 20--50\%,
with 465 failures (64.58\%). These results reveal substantial
policy capability gaps despite demonstrated driving
solutions.

Evaluating driving policies on scenarios generated by DriveVerse
reveals distinct limitations in task completion, collision avoidance,
and driving comfort. AnchorReasoning (Qwen3) records a CR of just
8.89\%, yet succeeds in only 37.78\% of scenarios, with most
failures attributable to insufficient route progress.
Qwen-Drive-R (SFT) attains a pre-contact C of 84.45\% and the
highest OS of 33.26, but still collides in 41.11\% of rollouts.

\subsection{Adversarial-Agent Effectiveness}
\label{sec:adversarial_effectiveness}

We evaluate the adversarial simulation subagent across six
interaction types: cut-in, lead-vehicle braking, crossing,
turn-across, junction merge, and opposite-side cut-in.
Pairing each with Reactive, TransFuser~\cite{chitta2022transfuser}, and SimLingo~\cite{renz2025simlingo} yields
18 scenario--policy conditions. We compare against Rule, Random,
SAFE-SIM~\cite{chang2024safesim}, and CCFM~\cite{li2026ccfm}. Within each condition, methods share the
scene configuration, random seed, initial vehicle states, and
controlled NPC. Each rollout spans 8\,s, with NPC decisions
at 4\,Hz.

Table~\ref{tab:adversarial_effectiveness} reports four outcome
rates. Valid target contact denotes sensor-confirmed contact
with the designated ego, with no NPC boundary violation or
non-target contact. Boundary violations measure sustained
departures of the NPC footprint from drivable lanes, while
non-target contacts involve other objects. To summarize encounter
criticality, we report the rate of cases with a minimum positive
time-to-collision (TTC)~\cite{minderhoud2001ttc} below 0.5\,s before contact or overlap.
TTC is computed by projecting oriented vehicle boxes at constant
velocity and heading.

The subagent achieves the highest valid target-contact rate
(38.89\%) and critical-encounter rate (55.56\%), compared with
33.33\% and 50.00\% for CCFM. Its boundary-violation and
non-target-contact rates are both 0, compared with 16.67\%
and 22.22\% for CCFM. These results demonstrate the subagent's
ability to construct targeted safety-critical interactions,
combining conflict intensity with precise targeting and
adherence to road boundaries.

\begin{table}[t]
\centering
\color{DCInk}
\small
\setlength{\tabcolsep}{1.25pt}
\renewcommand{\arraystretch}{1.2}
\caption{\textbf{Adversarial actor control in CARLA.} All metrics are in \%; best results are in \textbf{bold}.}
\label{tab:adversarial_effectiveness}
\begin{tabularx}{\columnwidth}{@{\hspace{\tabcolsep}}l*{4}{>{\centering\arraybackslash}X}@{\hspace{\tabcolsep}}}
\arrayrulecolor{DCClay}\toprule[0.8pt]
\arrayrulecolor{DCInk}
\rowcolor{DCIvory}
\raisebox{0.5ex}{\textbf{Method}}
& \shortstack{\footnotesize\textbf{Target}\\\footnotesize\textbf{contact}\, $\uparrow$}
& \shortstack{\footnotesize\textbf{TTC}\\\footnotesize$<0.5$\,s\, $\uparrow$}
& \shortstack{\footnotesize\textbf{Boundary}\\\footnotesize\textbf{violation}\, $\downarrow$}
& \shortstack{\footnotesize\textbf{Non-target}\\\footnotesize\textbf{contact}\, $\downarrow$} \\
\midrule[0.35pt]
\multicolumn{5}{l}{\footnotesize\textcolor{DCInk!70}{\textbf{Heuristic adversaries}}} \\
Rule & 22.22 & 27.78 & 5.56 & \textbf{0.00} \\
Random & 11.11 & 16.67 & \textbf{0.00} & \textbf{0.00} \\
\midrule[0.25pt]
\multicolumn{5}{l}{\footnotesize\textcolor{DCInk!70}{\textbf{Learning-based adversaries}}} \\
SAFE-SIM~\cite{chang2024safesim} & 5.56 & 5.56 & 5.56 & \textbf{0.00} \\
CCFM~\cite{li2026ccfm} & 33.33 & 50.00 & 16.67 & 22.22 \\
\midrule[0.35pt]
\multicolumn{5}{l}{\footnotesize\textcolor{DCInk!70}{\textbf{Agentic adversary}}} \\
\rowcolor{DCIvory}
\DCours{DriveVerse (ours)} & \textbf{38.89} & \textbf{55.56} & \textbf{0.00} & \textbf{0.00} \\
\bottomrule[0.65pt]
\end{tabularx}
\end{table}

\subsection{Reference-Policy Validation}
\label{sec:reference_validation}

We assess the driving competence of the agentic reference policy
on the official 220-route Bench2Drive benchmark~\cite{jia2024bench2drive}. All compared
policies operate in an oracle setting with access to ground-truth simulator information.
To examine scenario generalization, rule-based baselines are
evaluated with the scenario registry disabled, and learning-based
baselines are trained on a subset of CARLA scenarios with
million-scale interactions. Our system is developed using
100 examples from the corresponding subset. Table~\ref{tab:reference_validation} shows that the reference
achieves a Driving Score (DS) of 91.24 and an SR of 76.36\%,
surpassing CaRL, the strongest learning-based baseline in this
comparison, by 11.94 in DS and 23.66 in SR.
This performance supports the reference's role in DriveVerse:
successful rollouts provide concrete driving solutions for
assessing the empirical solvability of generated scenarios.

\begin{table}[t]
\centering
\color{DCInk}
\small
\setlength{\tabcolsep}{3pt}
\renewcommand{\arraystretch}{1.2}
\caption{\textbf{Reference-policy performance on Bench2Drive.}}
\label{tab:reference_validation}
\begin{tabularx}{\columnwidth}{@{\hspace{\tabcolsep}}l*{2}{>{\centering\arraybackslash}X}@{\hspace{\tabcolsep}}}
\arrayrulecolor{DCClay}\toprule[0.8pt]
\arrayrulecolor{DCInk}
\rowcolor{DCIvory}
\rule{0pt}{2.5ex}\textbf{Policy}
& \textbf{DS} $\uparrow$
& \textbf{SR (\%)} $\uparrow$ \\
\midrule[0.35pt]
\multicolumn{3}{l}{\footnotesize\textcolor{DCInk!70}{\textbf{Rule-based policies}}} \\
PDM-Lite~\cite{sima2024drivelm} & 86.82 & 74.40 \\
LEAD expert~\cite{nguyen2026lead} & 84.10 & 70.90 \\
\midrule[0.25pt]
\multicolumn{3}{l}{\footnotesize\textcolor{DCInk!70}{\textbf{Learning-based policies}}} \\
CaRL~\cite{jaeger2025carl} & 79.30 & 52.70 \\
Roach~\cite{zhang2021roach} & 50.53 & 10.45 \\
Think2Drive~\cite{li2024think2drive} & 47.21 & 20.91 \\
\midrule[0.35pt]
\multicolumn{3}{l}{\footnotesize\textcolor{DCInk!70}{\textbf{Agentic reference policy}}} \\
\rowcolor{DCIvory}
\DCours{DriveVerse (ours)} & \textbf{91.24} & \textbf{76.36} \\
\bottomrule[0.65pt]
\end{tabularx}
\end{table}

\subsection{Experience-Guided Scenario Generation}
\label{sec:experience_guided_generation}

\begin{figure}[t]
    \centering
    \includegraphics[width=\columnwidth]{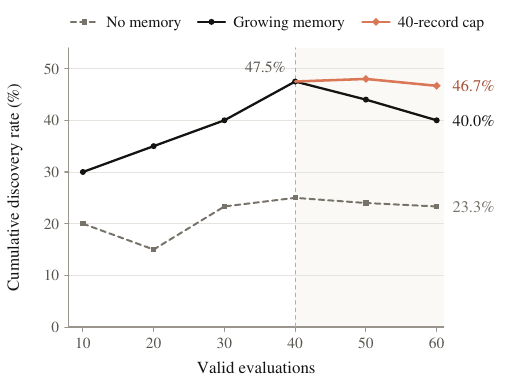}
    \caption{\textbf{Cumulative capability-gap discovery.}
    Each point shows the percentage of valid evaluations that yield
    a capability-gap sample through that checkpoint. The vertical
    dashed line marks where the capped run branches from growing memory.}
    \label{fig:experience-memory}
\end{figure}

We analyze the outer refinement loop across 60 valid evaluation
outcomes using SimWAM~\cite{zhao2026simwam} as the development policy, where a
\emph{capability-gap sample} requires reference success paired
with SimWAM failure. Accumulating experience in the Scenario Generation Subagent
initially improves generation efficiency, raising the cumulative
discovery rate from 30.0\% at 10 outcomes to a peak of 47.5\%
at 40 outcomes. Extending the history further to 60 outcomes
reduces the cumulative rate to 40.0\%,
indicating that excessive historical records introduce redundant
context and dilute prompt guidance. Based on this empirical
saturation point, we cap the experience memory at 40 records.

\paragraph{Experience Memory Budget.}
\label{sec:experience_memory_budget}

We compare two additional memory settings with the growing-memory run described above. The no-memory baseline uses no stored experience from earlier
evaluations. The capped run limits the experience store to 40 records
and branches from the growing run after its 40th valid evaluation.

We count an evaluation once its capability-gap status is determined
(Sec.~\ref{sec:solvability_curriculum}). A successful SimWAM~\cite{zhao2026simwam} rollout counts as a non-gap outcome
without a reference rollout. We compare the three memory settings under matched experimental
conditions, with 60 valid evaluations per setting.
Figure~\ref{fig:experience-memory}
shows cumulative discovery over the full evaluation history at each
checkpoint. For the two memory runs, we also compute the discovery rate
over the valid evaluations after the branch.

After the branch, capped memory yields capability-gap samples in 45\%
of valid evaluations, compared with 25\% for growing memory. The
capped run's cumulative rate stays between 46.7\% and 48.0\% at the
post-branch checkpoints, ending 6.7 percentage points above growing
memory. The no-memory baseline stays between 23.3\% and 25.0\% from
the midpoint onward and ends at 23.3\%.

\section{Conclusion}
\label{sec:conclusion}

We presented DriveVerse, an agentic driving world model for constructing and refining interactive driving scenarios through controllable multi-view video generation and evaluation feedback.
Building on this framework, we established a curated benchmark of 90 empirically solvable safety-critical scenarios.
Across 720 closed-loop rollouts, eight driving-policy configurations achieved success rates of only 20--50\%, demonstrating DriveVerse's ability to expose policy capability gaps through challenging yet empirically solvable interactions.

\begingroup
\small
\setlength{\bibsep}{0pt}
\bibliographystyle{ieeenat_fullname}
\bibliography{references}

\begin{thebibliography}{62}
\providecommand{\natexlab}[1]{#1}
\providecommand{\url}[1]{\texttt{#1}}
\expandafter\ifx\csname urlstyle\endcsname\relax
  \providecommand{\doi}[1]{doi: #1}\else
  \providecommand{\doi}{doi: \begingroup \urlstyle{rm}\Url}\fi

\bibitem[{Anthropic}(2026)]{anthropic2026opus55}
{Anthropic}.
\newblock {Claude Opus 5.5 System Card}.
\newblock
  \href{https://www.anthropic.com/claude-opus-5-5-system-card}{Anthropic},
  2026.

\bibitem[Bao et~al.(2026)Bao, Zhao, Zhu, Que, Yang, Yuan, and
  Li]{bao2026anchorreasoning}
Zhipeng Bao, Wenjie Zhao, Tianle Zhu, Haohua Que, Chence Yang, Geng Yuan, and
  Qianwen Li.
\newblock {AnchorReasoning: A Visual Grounding and Causal Reasoning Dataset in
  Long-Tail Autonomous Driving Scenarios}, 2026.

\bibitem[Basant et~al.(2026)Basant, Kar, Paschalidou, Wei, Ferroni, Cobo,
  Turki, Ling, Seo, Lucas, Wu, Wang, Lorraine, Gao, He, Tothova, Xie,
  Tyszkiewicz, Wu, de~Lutio, Li, Fidler, Kim, Shen, Cao, Pfaff, Lew, Wu, Ren,
  Lu, Zhang, Gojcic, and Wang]{basant2026omnidreams}
Aarti Basant, Amlan Kar, Despoina Paschalidou, Fangyin Wei, Francesco Ferroni,
  Guillermo~Garcia Cobo, Haithem Turki, Huan Ling, Jaewoo Seo, James Lucas,
  Jay~Zhangjie Wu, Jialiang Wang, Jonathan Lorraine, Jun Gao, Kai He, Katarina
  Tothova, Kevin Xie, Michal Tyszkiewicz, Qi Wu, Riccardo de Lutio, Ruilong Li,
  Sanja Fidler, Seung~Wook Kim, Tianchang Shen, Tianshi Cao, Tobias Pfaff,
  William Lew, Xindi Wu, Xuanchi Ren, Yifan Lu, Yuxuan Zhang, Zan Gojcic, and
  Zian Wang.
\newblock {NVIDIA OmniDreams: Real-Time Generative World Model for Closed-Loop
  Autonomous Vehicle Simulation}, 2026.

\bibitem[Caesar et~al.(2020)Caesar, Bankiti, Lang, Vora, Liong, Xu, Krishnan,
  Pan, Baldan, and Beijbom]{caesar2020nuscenes}
Holger Caesar, Varun Bankiti, Alex~H. Lang, Sourabh Vora, Venice~Erin Liong,
  Qiang Xu, Anush Krishnan, Yu Pan, Giancarlo Baldan, and Oscar Beijbom.
\newblock {nuScenes: A Multimodal Dataset for Autonomous Driving}.
\newblock In \emph{{Proceedings of the IEEE/CVF Conference on Computer Vision
  and Pattern Recognition (CVPR)}}, pages 11621--11631, 2020.

\bibitem[Caesar et~al.(2021)Caesar, Kabzan, Tan, Fong, Wolff, Lang, Fletcher,
  Beijbom, and Omari]{caesar2022nuplan}
Holger Caesar, Juraj Kabzan, Kok~Seang Tan, Whye~Kit Fong, Eric Wolff, Alex
  Lang, Luke Fletcher, Oscar Beijbom, and Sammy Omari.
\newblock {NuPlan: A closed-loop ML-based planning benchmark for autonomous
  vehicles}, 2021.

\bibitem[Chang et~al.(2024)Chang, Pittaluga, Tomizuka, Zhan, and
  Chandraker]{chang2024safesim}
Wei-Jer Chang, Francesco Pittaluga, Masayoshi Tomizuka, Wei Zhan, and Manmohan
  Chandraker.
\newblock {SAFE-SIM: Safety-Critical Closed-Loop Traffic Simulation with
  Diffusion-Controllable Adversaries}.
\newblock In \emph{European Conference on Computer Vision (ECCV)}, 2024.

\bibitem[Chen et~al.(2026{\natexlab{a}})Chen, Li, Xu, Lai, Xie, Luo, Jiang, Li,
  Chen, Wang, Zhang, and Yang]{chen2026vilta}
Qimao Chen, Fang Li, Shaoqing Xu, Zhiyi Lai, Zixun Xie, Yuechen Luo, Shengyin
  Jiang, Hanbing Li, Long Chen, Bing Wang, Yi Zhang, and Zhi-Xin Yang.
\newblock {VILTA: A VLM-in-the-Loop Adversary for Enhancing Driving Policy
  Robustness}, 2026{\natexlab{a}}.
\newblock Accepted to AAAI 2026.

\bibitem[Chen et~al.(2026{\natexlab{b}})Chen, Tang, Wang, Xu, Tian, Dai, Chu,
  Wang, Chen, and Chen]{chen2026driveforge}
Tianle Chen, Yizao Tang, Junhao Wang, Suzhe Xu, Yiyang Tian, Qiyu Dai, Mengyu
  Chu, Pengshuai Wang, Baoquan Chen, and Wenzheng Chen.
\newblock {DriveForge}: An open foundation for multi-camera driving video
  synthesis and real-time simulation.
\newblock \emph{arXiv preprint arXiv:2612.03708}, 2026{\natexlab{b}}.

\bibitem[Chi et~al.(2026)Chi, Miao, Shi, Wu, Wang, Chen, Dai, Li, Ren, Gao,
  Long, Duan, Lyu, Wu, and Liu]{chi2026agentgarten}
Jiawei Chi, Shangchen Miao, Zhiyuan Shi, Kailu Wu, Hanyang Wang, Weiliang Chen,
  Qiyu Dai, Chengyang Li, Jinshan Ren, Jun Gao, Mingsheng Long, Yueqi Duan,
  Jiangran Lyu, Jialong Wu, and Fangfu Liu.
\newblock {AgentGarten: Code Worlds for Evolving Agents}, 2026.

\bibitem[Chitta et~al.(2023)Chitta, Prakash, Jaeger, Yu, Renz, and
  Geiger]{chitta2022transfuser}
Kashyap Chitta, Aditya Prakash, Bernhard Jaeger, Zehao Yu, Katrin Renz, and
  Andreas Geiger.
\newblock {TransFuser}: Imitation with transformer-based sensor fusion for
  autonomous driving.
\newblock \emph{IEEE Transactions on Pattern Analysis and Machine
  Intelligence}, 45\penalty0 (11):\penalty0 12878--12895, 2023.

\bibitem[{DeepSeek-AI}(2026)]{deepseekai2026deepseekv41flash}
{DeepSeek-AI}.
\newblock {DeepSeek-V4.1-Flash: Pushing the Limits of KV Cache Compression}.
\newblock \href{https://arxiv.org/abs/2609.19969}{arXiv:2609.19969}, 2026.

\bibitem[Dennis et~al.(2020)Dennis, Jaques, Vinitsky, Bayen, Russell, Critch,
  and Levine]{dennis2020paired}
Michael Dennis, Natasha Jaques, Eugene Vinitsky, Alexandre Bayen, Stuart
  Russell, Andrew Critch, and Sergey Levine.
\newblock {Emergent Complexity and Zero-shot Transfer via Unsupervised
  Environment Design}.
\newblock In \emph{Advances in Neural Information Processing Systems}, 2020.

\bibitem[Dosovitskiy et~al.(2017)Dosovitskiy, Ros, Codevilla, Lopez, and
  Koltun]{dosovitskiy2017carla}
Alexey Dosovitskiy, German Ros, Felipe Codevilla, Antonio Lopez, and Vladlen
  Koltun.
\newblock {CARLA}: An open urban driving simulator.
\newblock In \emph{{Proceedings of the 1st Annual Conference on Robot
  Learning}}, pages 1--16. PMLR, 2017.

\bibitem[Fremont et~al.(2019)Fremont, Dreossi, Ghosh, Yue,
  Sangiovanni-Vincentelli, and Seshia]{fremont2019scenic}
Daniel~J. Fremont, Tommaso Dreossi, Shromona Ghosh, Xiangyu Yue, Alberto~L.
  Sangiovanni-Vincentelli, and Sanjit~A. Seshia.
\newblock {Scenic: A Language for Scenario Specification and Scene Generation}.
\newblock In \emph{Proceedings of the 40th ACM SIGPLAN Conference on
  Programming Language Design and Implementation (PLDI)}, 2019.

\bibitem[Gao et~al.(2024{\natexlab{a}})Gao, Chen, Xie, Hong, Li, Yeung, and
  Xu]{gao2024magicdrive}
Ruiyuan Gao, Kai Chen, Enze Xie, Lanqing Hong, Zhenguo Li, Dit-Yan Yeung, and
  Qiang Xu.
\newblock {MagicDrive}: Street view generation with diverse {3D} geometry
  control.
\newblock In \emph{{International Conference on Learning Representations}},
  2024{\natexlab{a}}.

\bibitem[Gao et~al.(2025)Gao, Chen, Xiao, Hong, Li, and
  Xu]{gao2025magicdrivev2}
Ruiyuan Gao, Kai Chen, Bo Xiao, Lanqing Hong, Zhenguo Li, and Qiang Xu.
\newblock {MagicDrive-V2: High-Resolution Long Video Generation for Autonomous
  Driving with Adaptive Control}.
\newblock In \emph{{Proceedings of the IEEE/CVF International Conference on
  Computer Vision (ICCV)}}, pages 28135--28144, 2025.

\bibitem[Gao et~al.(2024{\natexlab{b}})Gao, Yang, Chen, Chitta, Qiu, Geiger,
  Zhang, and Li]{gao2024vista}
Shenyuan Gao, Jiazhi Yang, Li Chen, Kashyap Chitta, Yihang Qiu, Andreas Geiger,
  Jun Zhang, and Hongyang Li.
\newblock {Vista: A Generalizable Driving World Model with High Fidelity and
  Versatile Controllability}.
\newblock In \emph{{Advances in Neural Information Processing Systems}}, pages
  91560--91596. Curran Associates, Inc., 2024{\natexlab{b}}.

\bibitem[Gulino et~al.(2023)Gulino, Fu, Luo, Tucker, Bronstein, Lu, Harb, Pan,
  Wang, Chen, Co-Reyes, Agarwal, Roelofs, Lu, Montali, Mougin, Yang, White,
  Faust, McAllister, Anguelov, and Sapp]{gulino2023waymax}
Cole Gulino, Justin Fu, Wenjie Luo, George Tucker, Eli Bronstein, Yiren Lu,
  Jean Harb, Xinlei Pan, Yan Wang, Xiangyu Chen, John Co-Reyes, Rishabh
  Agarwal, Rebecca Roelofs, Yao Lu, Nico Montali, Paul Mougin, Zoey Yang,
  Brandyn White, Aleksandra Faust, Rowan McAllister, Dragomir Anguelov, and
  Benjamin Sapp.
\newblock {Waymax: An Accelerated, Data-Driven Simulator for Large-Scale
  Autonomous Driving Research}.
\newblock In \emph{{Advances in Neural Information Processing Systems}}, pages
  7730--7742. Curran Associates, Inc., 2023.

\bibitem[Hoffman et~al.(2018)Hoffman, Tzeng, Park, Zhu, Isola, Saenko, Efros,
  and Darrell]{hoffman2018cycada}
Judy Hoffman, Eric Tzeng, Taesung Park, Jun-Yan Zhu, Phillip Isola, Kate
  Saenko, Alexei Efros, and Trevor Darrell.
\newblock {{C}y{CADA}: Cycle-Consistent Adversarial Domain Adaptation}.
\newblock In \emph{Proceedings of the 35th International Conference on Machine
  Learning}, pages 1989--1998, 2018.

\bibitem[Hu et~al.(2023)Hu, Russell, Yeo, Murez, Fedoseev, Kendall, Shotton,
  and Corrado]{hu2023gaia1}
Anthony Hu, Lloyd Russell, Hudson Yeo, Zak Murez, George Fedoseev, Alex
  Kendall, Jamie Shotton, and Gianluca Corrado.
\newblock {GAIA-1: A Generative World Model for Autonomous Driving}.
\newblock \emph{arXiv preprint arXiv:2309.17080}, 2023.

\bibitem[Jaeger et~al.(2025)Jaeger, Dauner, Beißwenger, Gerstenecker, Chitta,
  and Geiger]{jaeger2025carl}
Bernhard Jaeger, Daniel Dauner, Jens Beißwenger, Simon Gerstenecker, Kashyap
  Chitta, and Andreas Geiger.
\newblock {CaRL: Learning Scalable Planning Policies with Simple Rewards}.
\newblock In \emph{Conference on Robot Learning (CoRL)}, 2025.

\bibitem[Jia et~al.(2024)Jia, Yang, Li, Zhang, and Yan]{jia2024bench2drive}
Xiaosong Jia, Zhenjie Yang, Qifeng Li, Zhiyuan Zhang, and Junchi Yan.
\newblock {Bench2Drive: Towards Multi-Ability Benchmarking of Closed-Loop
  End-To-End Autonomous Driving}.
\newblock In \emph{{Advances in Neural Information Processing Systems}}, pages
  819--844. Curran Associates, Inc., 2024.

\bibitem[Li et~al.(2026)Li, Liang, Ding, Biswas, Hu, and Qin]{li2026ccfm}
Ke Li, Kaidi Liang, Yuxin Ding, Debojyoti Biswas, Xianbiao Hu, and Ruwen Qin.
\newblock {CCFM: Collision-Constrained Flow Matching for Safety-Critical
  Scenario Generation}.
\newblock In \emph{European Conference on Computer Vision (ECCV)}, 2026.

\bibitem[Li et~al.(2023)Li, Peng, Feng, Zhang, Xue, and Zhou]{li2023metadrive}
Quanyi Li, Zhenghao Peng, Lan Feng, Qihang Zhang, Zhenghai Xue, and Bolei Zhou.
\newblock {MetaDrive: Composing Diverse Driving Scenarios for Generalizable
  Reinforcement Learning}.
\newblock \emph{IEEE Transactions on Pattern Analysis and Machine
  Intelligence}, 45\penalty0 (3):\penalty0 3461--3475, 2023.

\bibitem[Li et~al.(2024)Li, Jia, Wang, and Yan]{li2024think2drive}
Qifeng Li, Xiaosong Jia, Shaobo Wang, and Junchi Yan.
\newblock {Think2Drive: Efficient Reinforcement Learning by Thinking in Latent
  World Model for Quasi-Realistic Autonomous Driving (in CARLA-v2)}.
\newblock In \emph{European Conference on Computer Vision (ECCV)}, 2024.

\bibitem[Ljungbergh et~al.(2024)Ljungbergh, Tonderski, Johnander, Caesar,
  {\AA}str{\"o}m, Felsberg, and Petersson]{ljungbergh2024neuroncap}
William Ljungbergh, Adam Tonderski, Joakim Johnander, Holger Caesar, Kalle
  {\AA}str{\"o}m, Michael Felsberg, and Christoffer Petersson.
\newblock {NeuroNCAP: Photorealistic Closed-loop Safety Testing for Autonomous
  Driving}.
\newblock In \emph{European Conference on Computer Vision (ECCV)}, 2024.

\bibitem[Ma et~al.(2025)Ma, Cao, Ding, Zhang, Wang, Ivanovic, Jiang, Pavone,
  and Xiao]{ma2025dvlmad}
Yingzi Ma, Yulong Cao, Wenhao Ding, Shuibai Zhang, Yan Wang, Boris Ivanovic,
  Ming Jiang, Marco Pavone, and Chaowei Xiao.
\newblock {dVLM-AD: Enhance Diffusion Vision-Language-Model for Driving via
  Controllable Reasoning}, 2025.

\bibitem[Minderhoud and Bovy(2001)]{minderhoud2001ttc}
Michiel~M. Minderhoud and Piet H.~L. Bovy.
\newblock {Extended time-to-collision measures for road traffic safety
  assessment}.
\newblock \emph{Accident Analysis and Prevention}, 33\penalty0 (1):\penalty0
  89--97, 2001.

\bibitem[Nguyen et~al.(2026)Nguyen, Fauth, Jaeger, Dauner, Igl, Geiger, and
  Chitta]{nguyen2026lead}
Long Nguyen, Micha Fauth, Bernhard Jaeger, Daniel Dauner, Maximilian Igl,
  Andreas Geiger, and Kashyap Chitta.
\newblock {LEAD: Minimizing Learner-Expert Asymmetry in End-to-End Driving}.
\newblock In \emph{Proceedings of the IEEE/CVF Conference on Computer Vision
  and Pattern Recognition (CVPR)}, 2026.

\bibitem[{NVIDIA}(2026{\natexlab{a}})]{nvidia2026cosmos3simauto}
{NVIDIA}.
\newblock {Cosmos3-Nano-Sim-Auto}.
\newblock \href{https://huggingface.co/nvidia/Cosmos3-Nano-Sim-Auto}{Model
  card}, 2026{\natexlab{a}}.

\bibitem[{NVIDIA}(2026{\natexlab{b}})]{nvidiaPhysicalAIAV}
{NVIDIA}.
\newblock {PhysicalAI-Autonomous-Vehicles}.
\newblock
  \href{https://huggingface.co/datasets/nvidia/PhysicalAI-Autonomous-Vehicles}{Dataset
  card}, 2026{\natexlab{b}}.

\bibitem[{OpenAI}(2026)]{openai2026gpt6}
{OpenAI}.
\newblock {GPT-6 Astra System Card}.
\newblock
  \href{https://deploymentsafety.openai.com/gpt-6-astra/sec:appendix-sol-luna}{GPT-6
  Sol and GPT-6 Luna appendix}, 2026.

\bibitem[Park et~al.(2023)Park, O'Brien, Cai, Morris, Liang, and
  Bernstein]{park2023generativeagents}
Joon~Sung Park, Joseph~C. O'Brien, Carrie~J. Cai, Meredith~Ringel Morris, Percy
  Liang, and Michael~S. Bernstein.
\newblock {Generative Agents: Interactive Simulacra of Human Behavior}.
\newblock In \emph{Proceedings of the 36th Annual ACM Symposium on User
  Interface Software and Technology (UIST)}, 2023.

\bibitem[Parker-Holder et~al.(2022)Parker-Holder, Jiang, Dennis, Samvelyan,
  Foerster, Grefenstette, and Rockt{\"a}schel]{parkerholder2022accel}
Jack Parker-Holder, Minqi Jiang, Michael Dennis, Mikayel Samvelyan, Jakob
  Foerster, Edward Grefenstette, and Tim Rockt{\"a}schel.
\newblock {Evolving Curricula with Regret-Based Environment Design}.
\newblock In \emph{Proceedings of the 39th International Conference on Machine
  Learning}, pages 17473--17498, 2022.

\bibitem[Rempe et~al.(2022)Rempe, Philion, Guibas, Fidler, and
  Litany]{rempe2022strive}
Davis Rempe, Jonah Philion, Leonidas~J. Guibas, Sanja Fidler, and Or Litany.
\newblock {Generating Useful Accident-Prone Driving Scenarios via a Learned
  Traffic Prior}.
\newblock In \emph{Proceedings of the IEEE/CVF Conference on Computer Vision
  and Pattern Recognition (CVPR)}, pages 17305--17315, 2022.

\bibitem[Ren et~al.(2025)Ren, Lu, Cao, Gao, Huang, Sabour, Shen, Pfaff, Wu,
  Chen, Kim, Gao, Leal-Taixe, Chen, Fidler, and Ling]{li2025cosmosdrivedreams}
Xuanchi Ren, Yifan Lu, Tianshi Cao, Ruiyuan Gao, Shengyu Huang, Amirmojtaba
  Sabour, Tianchang Shen, Tobias Pfaff, Jay~Zhangjie Wu, Runjian Chen,
  Seung~Wook Kim, Jun Gao, Laura Leal-Taixe, Mike Chen, Sanja Fidler, and Huan
  Ling.
\newblock {Cosmos-Drive-Dreams: Scalable Synthetic Driving Data Generation with
  World Foundation Models}, 2025.

\bibitem[Renz et~al.(2025)Renz, Chen, Arani, and Sinavski]{renz2025simlingo}
Katrin Renz, Long Chen, Elahe Arani, and Oleg Sinavski.
\newblock {SimLingo: Vision-Only Closed-Loop Autonomous Driving with
  Language-Action Alignment}.
\newblock In \emph{Proceedings of the IEEE/CVF Conference on Computer Vision
  and Pattern Recognition (CVPR)}, 2025.

\bibitem[Savitzky and Golay(1964)]{savitzky1964smoothing}
Abraham Savitzky and Marcel J.~E. Golay.
\newblock Smoothing and differentiation of data by simplified least squares
  procedures.
\newblock \emph{Analytical Chemistry}, 36\penalty0 (8):\penalty0 1627--1639,
  1964.

\bibitem[{SenseTime-FVG}(2025)]{opendwm2025}
{SenseTime-FVG}.
\newblock {OpenDWM: Open Driving World Models}.
\newblock Open-source software repository, 2025.

\bibitem[Shinn et~al.(2023)Shinn, Cassano, Berman, Gopinath, Narasimhan, and
  Yao]{shinn2023reflexion}
Noah Shinn, Federico Cassano, Edward Berman, Ashwin Gopinath, Karthik
  Narasimhan, and Shunyu Yao.
\newblock {Reflexion: Language Agents with Verbal Reinforcement Learning},
  2023.

\bibitem[Sima et~al.(2024)Sima, Renz, Chitta, Chen, Zhang, Xie, Beißwenger,
  Luo, Geiger, and Li]{sima2024drivelm}
Chonghao Sima, Katrin Renz, Kashyap Chitta, Li Chen, Hanxue Zhang, Chengen Xie,
  Jens Beißwenger, Ping Luo, Andreas Geiger, and Hongyang Li.
\newblock {DriveLM: Driving with Graph Visual Question Answering}.
\newblock In \emph{European Conference on Computer Vision (ECCV)}, 2024.

\bibitem[Sun et~al.(2020)Sun, Kretzschmar, Dotiwalla, Chouard, Patnaik, Tsui,
  Guo, Zhou, Chai, Caine, Vasudevan, Han, Ngiam, Zhao, Timofeev, Ettinger,
  Krivokon, Gao, Joshi, Zhang, Shlens, Chen, and Anguelov]{sun2020waymo}
Pei Sun, Henrik Kretzschmar, Xerxes Dotiwalla, Aurelien Chouard, Vijaysai
  Patnaik, Paul Tsui, James Guo, Yin Zhou, Yuning Chai, Benjamin Caine, Vijay
  Vasudevan, Wei Han, Jiquan Ngiam, Hang Zhao, Aleksei Timofeev, Scott
  Ettinger, Maxim Krivokon, Amy Gao, Aditya Joshi, Yu Zhang, Jonathon Shlens,
  Zhifeng Chen, and Dragomir Anguelov.
\newblock Scalability in perception for autonomous driving: Waymo open dataset.
\newblock In \emph{Proceedings of the IEEE/CVF Conference on Computer Vision
  and Pattern Recognition (CVPR)}, 2020.

\bibitem[Sun et~al.(2025)Sun, Lin, Shi, Zhang, Wu, and
  Zheng]{sun2025sparsedrive}
Wenchao Sun, Xuewu Lin, Yining Shi, Chuang Zhang, Haoran Wu, and Sifa Zheng.
\newblock {SparseDrive}: End-to-end autonomous driving via sparse scene
  representation.
\newblock In \emph{IEEE International Conference on Robotics and Automation
  (ICRA)}, pages 8795--8801, 2025.

\bibitem[Suo et~al.(2021)Suo, Regalado, Casas, and Urtasun]{suo2021trafficsim}
Simon Suo, Sebastian Regalado, Sergio Casas, and Raquel Urtasun.
\newblock {TrafficSim: Learning To Simulate Realistic Multi-Agent Behaviors}.
\newblock In \emph{Proceedings of the IEEE/CVF Conference on Computer Vision
  and Pattern Recognition (CVPR)}, pages 10400--10409, 2021.

\bibitem[Tian et~al.(2026)Tian, Li, Liu, Yang, Qiu, Li, Wang, Gao, Zhang, Wang,
  Ye, Chen, and Li]{tian2026simscale}
Haochen Tian, Tianyu Li, Haochen Liu, Jiazhi Yang, Yihang Qiu, Guang Li, Junli
  Wang, Yinfeng Gao, Zhang Zhang, Liang Wang, Hangjun Ye, Long Chen, and
  Hongyang Li.
\newblock {SimScale: Learning to Drive via Real-World Simulation at Scale}.
\newblock In \emph{Proceedings of the IEEE/CVF Conference on Computer Vision
  and Pattern Recognition (CVPR)}, pages 36365--36374, 2026.

\bibitem[Tobin et~al.(2017)Tobin, Fong, Ray, Schneider, Zaremba, and
  Abbeel]{tobin2017domain}
Josh Tobin, Rachel Fong, Alex Ray, Jonas Schneider, Wojciech Zaremba, and
  Pieter Abbeel.
\newblock {Domain Randomization for Transferring Deep Neural Networks from
  Simulation to the Real World}.
\newblock In \emph{IEEE/RSJ International Conference on Intelligent Robots and
  Systems (IROS)}, 2017.

\bibitem[Wang et~al.(2021)Wang, Pun, Tu, Manivasagam, Sadat, Casas, Ren, and
  Urtasun]{wang2021advsim}
Jingkang Wang, Ava Pun, James Tu, Sivabalan Manivasagam, Abbas Sadat, Sergio
  Casas, Mengye Ren, and Raquel Urtasun.
\newblock {AdvSim: Generating Safety-Critical Scenarios for Self-Driving
  Vehicles}.
\newblock In \emph{Proceedings of the IEEE/CVF Conference on Computer Vision
  and Pattern Recognition (CVPR)}, pages 9909--9918, 2021.

\bibitem[Wang et~al.(2024{\natexlab{a}})Wang, Zhu, Huang, Chen, Zhu, and
  Lu]{wang2024drivedreamer}
Xiaofeng Wang, Zheng Zhu, Guan Huang, Xinze Chen, Jiagang Zhu, and Jiwen Lu.
\newblock {DriveDreamer}: Towards real-world-driven world models for autonomous
  driving.
\newblock In \emph{{Computer Vision -- ECCV 2024}}, 2024{\natexlab{a}}.

\bibitem[Wang et~al.(2024{\natexlab{b}})Wang, He, Fan, Li, Chen, and
  Zhang]{wang2024drivewm}
Yuqi Wang, Jiawei He, Lue Fan, Hongxin Li, Yuntao Chen, and Zhaoxiang Zhang.
\newblock {Driving into the Future: Multiview Visual Forecasting and Planning
  with World Model for Autonomous Driving}.
\newblock In \emph{Proceedings of the IEEE/CVF Conference on Computer Vision
  and Pattern Recognition (CVPR)}, pages 14749--14759, 2024{\natexlab{b}}.

\bibitem[Wei et~al.(2024)Wei, Wang, Lu, Xu, Liu, Zhao, Chen, and
  Wang]{wei2024chatsim}
Yuxi Wei, Zi Wang, Yifan Lu, Chenxin Xu, Changxing Liu, Hao Zhao, Siheng Chen,
  and Yanfeng Wang.
\newblock {Editable Scene Simulation for Autonomous Driving via Collaborative
  LLM-Agents}.
\newblock In \emph{Proceedings of the IEEE/CVF Conference on Computer Vision
  and Pattern Recognition (CVPR)}, pages 15077--15087, 2024.

\bibitem[{XPeng} et~al.(2026){XPeng}, Wang, Sun, Zheng, Zhang, Jiang, Chen,
  Lin, Zheng, Deng, Yang, Chen, Xu, Wang, Wang, Cheng, Liu, Chen, Deng, Chen,
  Choo, Xie, Li, Liu, Liu, Zheng, Lv, Yang, Guo, Zeng, Zhang, Ma, Wang, Zhang,
  and Peng]{xpeng2026xworld16}
{XPeng}, Boyang Wang, Boyi Sun, Chaoda Zheng, Dongbin Zhang, Guangfeng Jiang,
  Hanlong Chen, Hongbin Lin, Jianlei Zheng, Jinhao Deng, Kai Yang, Kangjie
  Chen, Linkun Xu, Minqi Wang, Puyi Wang, Rongliang Cheng, Ruixin Liu, Shijia
  Chen, Shuang Deng, Sijia Chen, Sin~Wai Choo, Tianyuan Xie, Xiangyu Li,
  Xianming Liu, Xingjie Liu, Xinlong Zheng, Xuejie Lv, Xuezhi Yang, Yi Guo,
  Yixiao Zeng, Yu Zhang, Yuecheng Ma, Yuhao Wang, Yuqi Zhang, and Yuxin Peng.
\newblock {X-World 1.6: Building Controllable Virtual Cities with World
  Models}.
\newblock \emph{arXiv preprint arXiv:2611.00596}, 2026.

\bibitem[Yan et~al.(2026)Yan, Zheng, Chen, Qu, Shen, Zhou, Tu, Wang, Chen, Ye,
  Sun, zhong Xu, and Shen]{yan2026causaldrive}
Tianyi Yan, Huan Zheng, Dubing Chen, Meizhi Qu, Yingying Shen, Lijun Zhou,
  Mingfei Tu, Bing Wang, Guang Chen, Hangjun Ye, Haiyang Sun, Cheng zhong Xu,
  and Jianbing Shen.
\newblock {CausalDrive: Real-time Causal World Models for Autonomous Driving}.
\newblock \emph{arXiv preprint arXiv:2606.15341}, 2026.

\bibitem[Yang et~al.(2025)Yang, Wen, Wei, Ma, Mei, Li, Lei, Fu, Cai, Dou, He,
  Liu, Shi, and Qiao]{yang2025drivearena}
Xuemeng Yang, Licheng Wen, Tiantian Wei, Yukai Ma, Jianbiao Mei, Xin Li, Wenjie
  Lei, Daocheng Fu, Pinlong Cai, Min Dou, Liang He, Yong Liu, Botian Shi, and
  Yu Qiao.
\newblock {DriveArena: A Closed-loop Generative Simulation Platform for
  Autonomous Driving}.
\newblock In \emph{{Proceedings of the IEEE/CVF International Conference on
  Computer Vision (ICCV)}}, pages 26933--26943, 2025.

\bibitem[Yao et~al.(2023)Yao, Zhao, Yu, Du, Shafran, Narasimhan, and
  Cao]{yao2023react}
Shunyu Yao, Jeffrey Zhao, Dian Yu, Nan Du, Izhak Shafran, Karthik Narasimhan,
  and Yuan Cao.
\newblock {ReAct: Synergizing Reasoning and Acting in Language Models}.
\newblock In \emph{International Conference on Learning Representations
  (ICLR)}, 2023.

\bibitem[You et~al.(2024)You, Jia, Zhang, Zhu, and Yan]{you2024bench2driver}
Junqi You, Xiaosong Jia, Zhiyuan Zhang, Yutao Zhu, and Junchi Yan.
\newblock {Bench2Drive-R: Turning Real World Data into Reactive Closed-Loop
  Autonomous Driving Benchmark by Generative Model}, 2024.

\bibitem[Zhan et~al.(2026)Zhan, Chen, Wang, He, Niu, Guo, Yin, Ren, Zhang, and
  Zheng]{zhan2026composia}
Yifan Zhan, Zhengqing Chen, Qingjie Wang, Zhuo He, Muyao Niu, Xiaoyang Guo, Wei
  Yin, Weiqiang Ren, Qian Zhang, and Yinqiang Zheng.
\newblock {Composing Driving Worlds through Disentangled Control for
  Adversarial Scenario Generation}.
\newblock In \emph{European Conference on Computer Vision (ECCV)}, 2026.

\bibitem[Zhang et~al.(2026)Zhang, Wang, Gao, Wu, Cao, Han, Ivanovic, Liu,
  Pavone, Han, Zhou, and Xie]{zhang2026fastddrive}
Kewei Zhang, Jin Wang, Sensen Gao, Chengyue Wu, Yulong Cao, Songyang Han, Boris
  Ivanovic, Langechuan Liu, Marco Pavone, Song Han, Daquan Zhou, and Enze Xie.
\newblock {Fast-dDrive: Efficient Block-Diffusion VLM for Autonomous Driving},
  2026.

\bibitem[Zhang et~al.(2021)Zhang, Liniger, Dai, Yu, and
  Van~Gool]{zhang2021roach}
Zhejun Zhang, Alexander Liniger, Dengxin Dai, Fisher Yu, and Luc Van~Gool.
\newblock {End-to-End Urban Driving by Imitating a Reinforcement Learning
  Coach}.
\newblock In \emph{Proceedings of the IEEE/CVF International Conference on
  Computer Vision (ICCV)}, 2021.

\bibitem[Zhao et~al.(2025)Zhao, Wang, Zhu, Chen, Huang, Bao, and
  Wang]{zhao2024drivedreamer2}
Guosheng Zhao, Xiaofeng Wang, Zheng Zhu, Xinze Chen, Guan Huang, Xiaoyi Bao,
  and Xingang Wang.
\newblock {DriveDreamer-2}: {LLM}-enhanced world models for diverse driving
  video generation.
\newblock In \emph{{Proceedings of the AAAI Conference on Artificial
  Intelligence}}, pages 10412--10420, 2025.

\bibitem[Zhao et~al.(2026)Zhao, Zhou, Xu, Sun, Zhou, Wu, Li, Liang, and
  Bai]{zhao2026simwam}
Zongchuang Zhao, Xin Zhou, Tianyang Xu, Zhengyang Sun, Kaixuan Zhou, Yu Wu,
  Honglin Li, Dingkang Liang, and Xiang Bai.
\newblock {SimWAM: A Simple World Action Model for End-to-End Autonomous
  Driving}, 2026.

\bibitem[Zheng et~al.(2026)Zheng, Huang, Sun, Li, and Zhao]{zheng2026drivema}
Weicheng Zheng, Yixin Huang, Qiao Sun, Derun Li, and Hang Zhao.
\newblock {DriveMA: Driving Vision-Language-Action Models with verifiable
  Meta-Actions}, 2026.

\bibitem[Zhou et~al.(2026)Zhou, Zhao, Yang, Li, Zhong, Bai, Chu, Chen, Li,
  Tang, Wang, Yang, Zhang, Liu, Liang, and Bai]{zhou2026qwendrive}
Xin Zhou, Zongchuang Zhao, Zhibo Yang, Mingsheng Li, Humen Zhong, Shuai Bai, Du
  Chu, Ruizhe Chen, Zhaohai Li, Jun Tang, Qiuyue Wang, Mingkun Yang, Jiazhao
  Zhang, Dayiheng Liu, Dingkang Liang, and Xiang Bai.
\newblock {Qwen-Drive-1.0: An Initial Step towards a Vision-Language Foundation
  Model for Autonomous Driving}, 2026.

\end{thebibliography}
\endgroup
\clearpage
\appendix
\twocolumn[
  \centering
  {\Large \textbf{Appendix}}\par
  \vspace{1.0em}
]
\makeatletter
\renewcommand{\cvprsection}{\@startsection{section}{1}{\z@}
  {-10pt plus -2pt minus -2pt}{7pt}
  {\normalfont\bfseries\fontsize{10.4pt}{12pt}\selectfont}}
\makeatother
\section{Evaluation Protocol and Metric Computation}
\label{supp:metric-computation}

\paragraph{Rollouts and statistical units.}
Table~\ref{tab:driveverse_results} of the main paper reports results from closed-loop
rollouts for each configuration on the shared cohort of
$N=90$ scenarios.
The episode log provides ego and participant states,
route coordinates, and the scenario horizon.
The run result provides ego-contact events, control handoff,
and policy receipts.
The evaluation window for scenario $i$ is
$[t_{0,i}, t_{1,i}]$.
The start $t_{0,i}$ is the control handoff timestamp,
or the first policy receipt when the rollout begins
with a policy decision.
The end $t_{1,i}$ is the earliest of the scenario horizon,
the last logged state timestamp, and the first ego-contact
timestamp when contact occurs.

Section~\ref{sec:implementation} of the main paper specifies 60\,Hz motion
integration, 20\,Hz visual observations, and 1.25\,Hz ego
replanning. Contact kinematics and route interpolation
use native state timestamps, and comfort quantities
are resampled to 20\,Hz.

\paragraph{Success rate (SR) and collision rate (CR).}
Following Sec.~\ref{sec:benchmark_metrics} of the main paper, a rollout $i$
is counted as a collision ($K_i=1$) if the ego vehicle
collides with any agent or obstacle, and $K_i=0$ otherwise.
A rollout is counted as a success ($S_i=1$) if it is
collision-free ($K_i=0$), completes the episode without
early termination, and achieves non-trivial progress along
the reference route---exceeding a scenario-dependent
minimum displacement scaled by the initial speed and
horizon of the reference trajectory to filter out
stationary or stalling behaviors.

\paragraph{Impact velocity (IV).}
For $i \in \mathcal{C}$, where
$\mathcal{C} = \{i : K_i=1\}$, let $t_i$ be the earliest
ego-contact timestamp, and match the event's actor ID
to the participant position trace through the initial
actor roster.
The velocity of each of the two actors at $t_i$ is its
world-frame planar displacement divided by the duration
of the native state interval containing $t_i$, using the
interval ending at $t_i$ when $t_i$ is a logged timestamp.
The scenario-level impact velocity is
\begin{equation}
    \mathrm{IV}_i =
    \left\|
        \mathbf{v}^{\mathrm{ego}}_i(t_i)
        -
        \mathbf{v}^{\mathrm{other}}_i(t_i)
    \right\|_2
\end{equation}
in m/s.

\paragraph{Comfort (C).}
Comfort uses the ego trajectory over
$[t_{0,i}, t_{1,i})$ when the window ends at ego contact
and $[t_{0,i}, t_{1,i}]$ otherwise.
Planar velocity is formed from logged speed and unit
heading, and yaw is unwrapped from heading.
Velocity and yaw are differentiated with second-order
finite differences on the native timestamps.
Planar acceleration, unwrapped yaw, and yaw rate are
linearly interpolated onto a 20\,Hz grid anchored at
$t_{0,i}$ and restricted to the support of the retained
trajectory.

The grid is divided into consecutive segments of
20 samples (nominally 1\,s each), and an incomplete
trailing segment is discarded.
Within each segment, planar acceleration is projected
onto the heading and its left normal, and a seven-sample
second-order Savitzky--Golay filter~\cite{savitzky1964smoothing} smooths the
longitudinal and lateral components and the yaw rate.
The same polynomial differentiator yields yaw acceleration
from yaw rate, longitudinal jerk from the smoothed
longitudinal acceleration, and planar jerk from the
smoothed planar acceleration.

We use the default comfort thresholds documented in the
\href{https://github.com/motional/nuplan-devkit/blob/master/docs/metrics_description.md}
{nuPlan devkit}~\cite{caesar2022nuplan},
which were derived empirically from expert trajectories.
A segment is comfortable if every sample satisfies all
six bounds:
\begin{equation}
\begin{aligned}
    -4.05 < a_{\mathrm{lon}} &< 2.40
        && \mathrm{m/s^2}, \\
    |a_{\mathrm{lat}}| &< 4.89
        && \mathrm{m/s^2}, \\
    |\dot{\psi}| &< 0.95
        && \mathrm{rad/s}, \\
    |\ddot{\psi}| &< 1.93
        && \mathrm{rad/s^2}, \\
    |j_{\mathrm{lon}}| &< 4.13
        && \mathrm{m/s^3}, \\
    \|\mathbf{j}\|_2 &< 8.37
        && \mathrm{m/s^3}.
\end{aligned}
\end{equation}

\paragraph{Efficiency (E).}
For each scenario, we compare the test rollout's progress
against its reference rollout over the overlap of the
evaluation window $[t_{0,i}, t_{1,i}]$ and the logged
reference trajectory's time span.
We linearly interpolate the two route coordinates at
both endpoints and take their changes over the interval,
denoted $\Delta s_i$ and $\Delta s_i^{\mathrm{ref}}$,
respectively.
For $\Delta s_i^{\mathrm{ref}}>0$, efficiency is the ratio
of test to reference progress, clipped to $[0,1]$:
\begin{equation}
    E_i = \operatorname{clip}\!\left(
        \frac{\Delta s_i}{\Delta s_i^{\mathrm{ref}}},
        0, 1
    \right).
\end{equation}

\paragraph{Overall score (OS).}
A successful scenario contributes the equal-weight mean
$0.5 C_i + 0.5 E_i$ of its own fractional scores,
and an unsuccessful scenario contributes zero.

\begin{table*}[t]
\centering
\color{DCInk}
\small
\begin{minipage}[t]{\columnwidth}
\centering
\setlength{\tabcolsep}{1.6pt}
\renewcommand{\arraystretch}{1.10}
\caption{\textbf{CARLA adversarial actor control across VLMs (\%).}}
\label{tab:dv-modular-actors}
\begin{tabularx}{\linewidth}{@{\hspace{2.5pt}}l
  >{\hsize=.95\hsize\centering\arraybackslash}X
  >{\hsize=.93\hsize\centering\arraybackslash}X
  >{\hsize=1.09\hsize\centering\arraybackslash}X
  >{\hsize=1.03\hsize\centering\arraybackslash}X@{\hspace{2.5pt}}}
\arrayrulecolor{DCClay}\toprule[0.8pt]
\arrayrulecolor{DCInk}
\rowcolor{DCIvory}
\raisebox{0.5ex}{\textbf{Method}}
& \shortstack{\footnotesize\textbf{Target}\\\footnotesize\textbf{contact}\, $\uparrow$}
& \shortstack{\footnotesize\textbf{TTC}\\\footnotesize$<0.5$\,s\, $\uparrow$}
& \shortstack{\footnotesize\textbf{Boundary}\\\footnotesize\textbf{violation}\, $\downarrow$}
& \shortstack{\footnotesize\textbf{Off-target}\\\footnotesize\textbf{contact}\, $\downarrow$} \\
\midrule[0.35pt]
DeepSeek-V4.1 Flash & 33.33 & 44.44 & \textbf{0.00} & \textbf{0.00} \\
GPT-6 Luna & 27.78 & \textbf{55.56} & \textbf{0.00} & \textbf{0.00} \\
Opus 5.5 & -- & -- & -- & -- \\
\midrule[0.25pt]
\rowcolor{DCIvory}
\textbf{GPT-6 Astra} & \textbf{38.89} & \textbf{55.56} & \textbf{0.00} & \textbf{0.00} \\
\bottomrule[0.65pt]
\end{tabularx}
\end{minipage}\hfill
\begin{minipage}[t]{\columnwidth}
\centering
\setlength{\tabcolsep}{4pt}
\renewcommand{\arraystretch}{1.42}
\caption{\textbf{VLM reference-policy results on Bench2Drive.}}
\label{tab:dv-modular-reference}
\begin{tabularx}{\linewidth}{@{\hspace{\tabcolsep}}l*{2}{>{\centering\arraybackslash}X}@{\hspace{\tabcolsep}}}
\arrayrulecolor{DCClay}\toprule[0.8pt]
\arrayrulecolor{DCInk}
\rowcolor{DCIvory}
\vphantom{\shortstack{\footnotesize\textbf{Target}\\\footnotesize\textbf{contact}}}\raisebox{0.5ex}{\textbf{Policy}}
& \raisebox{0.5ex}{\textbf{DS} $\uparrow$}
& \raisebox{0.5ex}{\textbf{SR (\%)} $\uparrow$} \\
\midrule[0.35pt]
DeepSeek-V4.1 Flash & 88.73 & 70.45 \\
GPT-6 Luna & 80.72 & 54.55 \\
\midrule[0.25pt]
\rowcolor{DCIvory}
\textbf{GPT-6 Astra} & \textbf{91.24} & \textbf{76.36} \\
\bottomrule[0.65pt]
\end{tabularx}
\end{minipage}
\end{table*}

\begin{figure*}[b]
  \centering
  \captionsetup{hypcap=false}
  \input{appendix/modular_figure}
\end{figure*}
\section{Modular Interfaces and Component Replacement}
\label{supp:modular-replacement}

DriveVerse provides separate interfaces for the subagent VLMs, the
observation generator \(W\) (Eq.~(\ref{eq:closed_loop_interaction}) of the main paper), and the data
source used to initialize the scene bundle \((s_0, o_0, m)\)
(Sec.~\ref{sec:benchmark_construction} of the main paper). In the configuration used for our
benchmark, we use GPT-6 Astra~\cite{openai2026gpt6} for all three subagents,
OpenDWM~\cite{opendwm2025} to generate visual observations, and Waymo
data~\cite{sun2020waymo} to initialize the scenes.

\paragraph{VLM replacement.}
We test DeepSeek-V4.1 Flash~\cite{deepseekai2026deepseekv41flash}
and GPT-6 Luna~\cite{openai2026gpt6} in place of GPT-6 Astra for
the adversarial simulation subagent in CARLA~\cite{dosovitskiy2017carla}
and for the agentic reference ego policy on Bench2Drive~\cite{jia2024bench2drive}.
Tables~\ref{tab:dv-modular-actors} and~\ref{tab:dv-modular-reference}
cover all 18 actor-control conditions and all 220 reference-policy routes,
respectively (Secs.~\ref{sec:adversarial_effectiveness} and~\ref{sec:reference_validation}).

Reference ego performance is more sensitive to backbone choice in
these tests. GPT-6 Astra achieves a 76.36\% success rate on
Bench2Drive, compared with 70.45\% for DeepSeek-V4.1 Flash and
54.55\% for GPT-6 Luna (Table~\ref{tab:dv-modular-reference}).
In CARLA, the three scored actor models differ by at most two cases
in both valid target contacts and cases with
time-to-collision (TTC)~\cite{minderhoud2001ttc} below 0.5\,s
(Table~\ref{tab:dv-modular-actors}). Opus 5.5~\cite{anthropic2026opus55} declined
actor-control requests, limiting its evaluation coverage.

\paragraph{Video generation and first-frame sources.}
The observation interface in Eq.~(\ref{eq:closed_loop_interaction}) of the main paper pairs
interchangeable video generators with source-specific first frames
and scene conditions.
Figure~\ref{fig:dv-modular-views} shows camera observations for
three generator--source pairings.

\end{document}